\documentclass[conference]{IEEEtran}

\usepackage{fontspec}
\usepackage{cite}
\usepackage{amsmath,amssymb,amsfonts}
\usepackage{algorithmic}
\usepackage{graphicx}
\usepackage{textcomp}
\usepackage{xcolor}
\usepackage{booktabs}
\usepackage{url}
\usepackage{multirow}

\newcommand{\myheading}[1]{%
    \if@nobreak
    \else
        \vspace{0.5mm}%
    \fi
    \noindent\textbf{#1.}%
}

\def\BibTeX{{\rm B\kern-.05em{\sc i\kern-.025em b}\kern-.08em
    T\kern-.1667em\lower.7ex\hbox{E}\kern-.125emX}}
\begin{document}

\title{HeRDA: Healthy-Reference Domain Adaptation for Plant Disease Diagnosis}

\author{
\IEEEauthorblockN{Tatsuki Azegami, Takuro Kawada, Yuji Arima, and Hitoshi Iyatomi}
\IEEEauthorblockA{
\textit{Hosei University, Tokyo, Japan} \\
\textit{tatsuki.azegami.7f@stu.hosei.ac.jp, takuro.kawada.3g@stu.hosei.ac.jp, yuji.a.20010416@gmail.com, iyatomi@hosei.ac.jp}
}
}

\maketitle
\makeatother

\begin{abstract}
    Image-based plant disease diagnosis using mobile devices has attracted increasing attention as a practical tool for crop management. However, diagnostic models trained in one environment often perform poorly in unseen fields due to variations in imaging conditions and cultivation environments. Collecting labeled diseased images from each new field is costly and difficult, limiting practical deployment. To address this challenge, we propose Healthy-Reference Domain Adaptation (HeRDA), which adapts a diagnostic model using only a small number of healthy images from the target domain. HeRDA represents image features relative to domain-specific healthy reference vectors (HRVs), aiming to reduce the influence of domain-dependent components shared between healthy and diseased images while emphasizing disease-related deviations. For target-domain inference, the HRV is estimated from healthy target-domain images, enabling adaptation without collecting diseased target samples or updating model parameters. Experiments on a three-class eggplant disease dataset collected from eight fields demonstrated that HeRDA improved the macro F1-score from 66.95\% to 71.34\% using only 30 healthy target-domain images. These results suggest the potential of HeRDA for mobile-based plant disease diagnosis across diverse agricultural environments.

\end{abstract}


\section{Introduction}
\label{sec:introduction}

Plant diseases pose a major threat to stable crop production and global food security~\cite{fao_plant_production_about}.
Early diagnosis and appropriate disease management are therefore essential for mitigating their impact.
Because conventional diagnosis often requires specialized expertise and can be costly, image-based plant disease diagnosis systems have been extensively studied for deployment on mobile devices~\cite{upadhyay2025deep}.

Plant disease images can vary substantially across growing environments and fields, even for the same disease~\cite{shibuya2021validation}.
In addition to biological variation, images acquired under real agricultural conditions also vary considerably in illumination, background, camera-to-subject distance, and imaging devices.
Consequently, models may achieve high accuracy on held-out samples from the same domain used for training, yet perform poorly on images collected in different domains~\cite{mohanty2016using, shibuya2021validation}.
A possible explanation is that the training data do not adequately capture the variations encountered in unseen environments.
However, collecting large-scale, reliably annotated datasets across diverse domains is costly and difficult.
A previous study showed that cross-domain diagnostic performance remained limited even with over 220,000 high-quality plant disease images collected for four crops across 24 prefectures~\cite{shibuya2021validation}.
These observations highlight the need for robust diagnosis under domain shift without large-scale data collection.

Various approaches have been investigated to improve robustness to domain shift by enhancing generalization from available training data.
Data augmentation is widely used to diversify training data through geometric transformations, color perturbations, and synthetic image generation~\cite{kanno2021ppig, muhammad2023harnessing}.
Domain generalization, meanwhile, aims to improve performance on unseen domains by leveraging variations across source domains during training~\cite{muandet2013domain, zhan2025domain}.
Such source-based approaches may still struggle to generalize to unseen target domains when domain variations are large and diverse~\cite{zheng2023toward, wang2023lost, zhan2025domain}.

In contrast, domain adaptation (DA) addresses source–target distribution discrepancies to improve target-domain performance~\cite{bendavid2006analysis}. 
Unsupervised DA, a major setting of DA, uses unlabeled target-domain data to reduce the source--target distribution gap.
Representative approaches include DANN~\cite{ganin2016domain} and DeepCORAL~\cite{sun2016deep}, which align feature distributions across domains~\cite{wu2023from, prasad2024cross}. 
Collecting sufficient, representative target-domain data remains difficult in agricultural settings, even without annotation, due to limited or imbalanced samples.
Test-time adaptation updates the model using unlabeled target samples observed during inference~\cite{wang2021tent, fu2025robust}.
Such unsupervised adaptation may suffer from negative transfer, potentially degrading target-domain performance~\cite{guarneros2021a}.

Semi-supervised DA~\cite{saito2019semi} and few-shot adaptation~\cite{motiian2017few, nogami2025robust} have shown promising results using a small number of labeled target samples~\cite{khehra2026uav, kudo2024few, yang2024from}.
These approaches typically require labeled target-domain samples from multiple classes, including diseased samples.
Collecting and annotating even a small number of such samples can be costly and difficult, especially under class imbalance~\cite{xu2024plant}.
This motivates adaptation using target-domain information available at lower acquisition and annotation cost.

To address these limitations, we introduce Healthy-Reference Domain Adaptation (HeRDA), which uses healthy target-domain images as a domain-specific reference.
Healthy images are generally more accessible than diseased ones, providing practical target-domain information.
HeRDA transforms features relative to this reference to reduce the influence of domain-dependent feature components estimated from healthy images.
It requires no model retraining or diseased target-domain samples, making it potentially suitable for mobile applications where additional training is impractical.

\section{Healthy-Reference Domain Adaptation}
\label{sec:method}

\begin{figure}[t!]
\centerline{\includegraphics[width=\columnwidth] {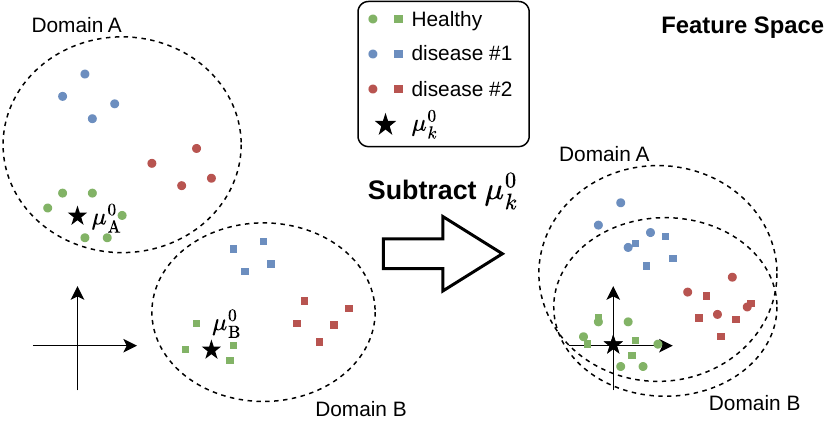}}
\caption{Conceptual illustration of HeRDA's key hypothesis: features are represented relative to the healthy state by subtracting the domain-specific healthy reference \(\boldsymbol{\mu}_k^{0}\).}
\label{fig:hypothesis}
\end{figure}

We introduce Healthy-Reference Domain Adaptation (HeRDA), which leverages a small number of healthy target-domain images to mitigate domain shift and improve classification. HeRDA achieves adaptation by transforming input features using a target-domain-specific healthy reference, rather than by updating model parameters.
As shown in Fig.~\ref{fig:hypothesis}, HeRDA represents each input relative to its domain-specific healthy reference to reduce the influence of domain-dependent variations and make disease-related deviations relatively more prominent.

\myheading{Motivation and Underlying Hypothesis}
We index the healthy class by \(d=0\) and disease classes by \(d\in\{1, 2, \ldots,D\}\). Let \(\boldsymbol{\mu}_k^{0}\) denote the representative feature of healthy plants in domain \(k\). We assume that the image encoder output \(h(\boldsymbol{x})\) can be approximately decomposed as
\begin{equation}
h(\boldsymbol{x}) \approx \boldsymbol{\mu}_k^{0} + \boldsymbol{\Delta}_k^{d} + \delta(\boldsymbol{x}),
\end{equation}
where \(\boldsymbol{\Delta}_k^{d}\) denotes the class-dependent feature deviation from the healthy reference \(\boldsymbol{\mu}_k^{0}\), with \(\boldsymbol{\Delta}_k^{0} \approx \mathbf{0}\), and \(\delta(\boldsymbol{x})\) represents sample-specific variations arising from plant-specific and image-specific factors.
For healthy images, the disease-related deviation is assumed to be negligible, whereas diseased images exhibit class-dependent deviations from the healthy reference.
Accordingly, subtracting the representative healthy feature \(\boldsymbol{\mu}_k^{0}\) of the same domain from an input feature yields
\begin{equation}
\tilde{h}(\boldsymbol{x}) = h(\boldsymbol{x}) - \boldsymbol{\mu}_k^{0} \approx \boldsymbol{\Delta}_k^{d} + \delta(\boldsymbol{x}).
\end{equation}

By transforming the feature representation in each domain \(k\) relative to \(\boldsymbol{\mu}_k^{0}\), we aim to reduce the influence of domain-dependent feature components shared by healthy and diseased plants, such as those arising from imaging and cultivation environments.
Consequently, the disease-related deviation \(\boldsymbol{\Delta}_k^{d}\) from the healthy state is expected to become relatively more prominent, although domain-dependent variations are not necessarily completely removed.
If disease-related deviations are similar across domains, subtracting the domain-specific healthy reference can bring diseased features from different domains closer together, potentially improving cross-domain classification.
The resulting difference vector \(\tilde{h}(\boldsymbol{x})\) is used for both training and evaluation of the classifier.
Based on this hypothesis, we construct HeRDA, which represents input features relative to healthy plant features in each domain, thereby mitigating the influence of domain shift.

\begin{figure*}[t!]
\centerline{\includegraphics[width=\linewidth] {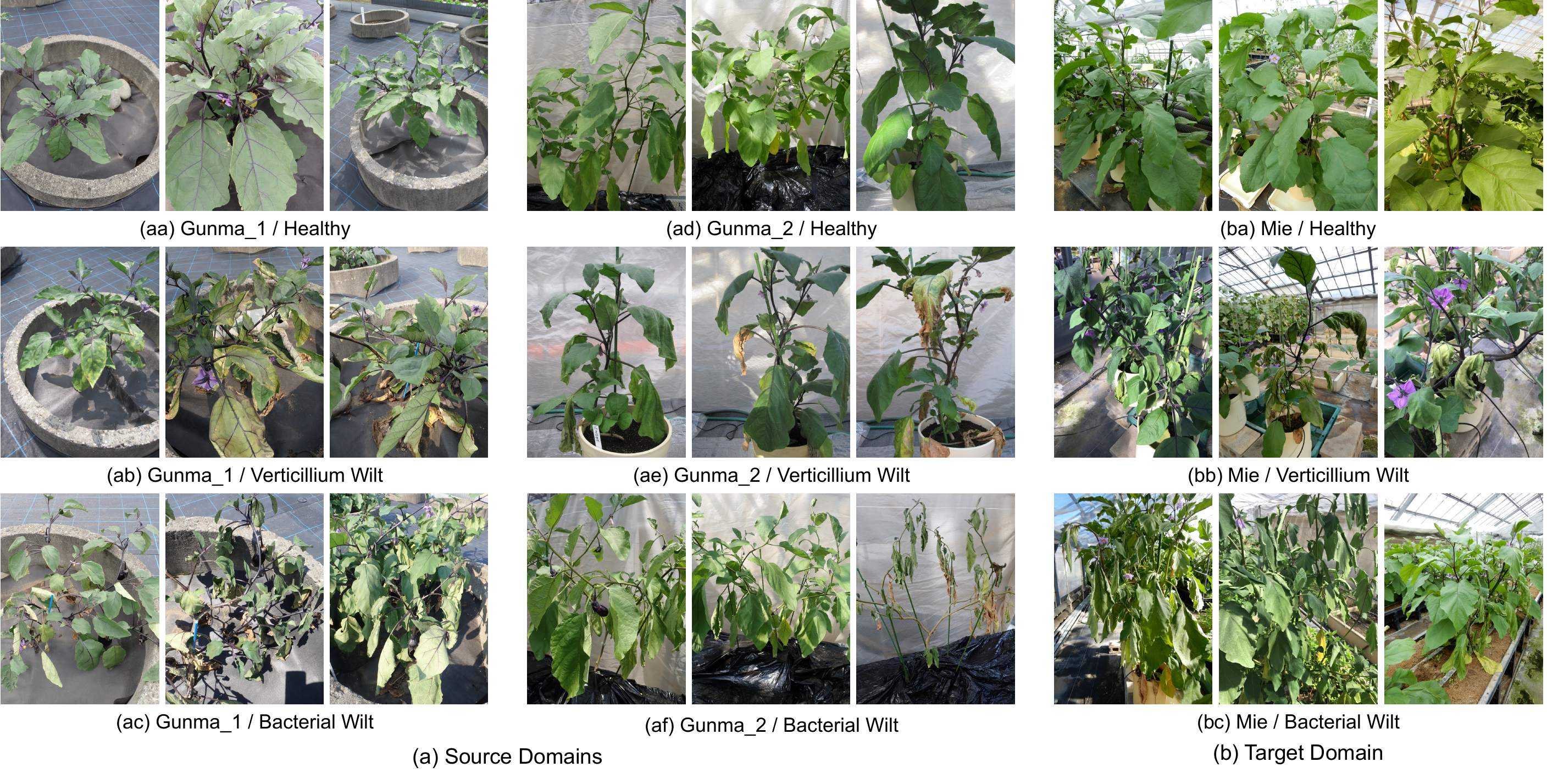}}
\caption{Examples of eggplant images from the source and target domains in the main experimental setting.
Images from different domains exhibit substantial variations in background, illumination, plant appearance, and growth conditions, even within the same class.}
\label{fig:dataset}
\end{figure*}
\begin{table*}[htbp]
\centering
\caption{Number of images for each class and domain in the main experimental setting.
Domain names indicate the prefecture in which the images were collected,
while numbered domains represent independent fields within the same prefecture.}
\label{tab:dataset}
\begin{tabular}{lrrrrrrrr}
\toprule
\multirow{2.5}{*}{Domain}
& \multicolumn{7}{c}{Train} & \multicolumn{1}{c}{Test} \\
\cmidrule(lr){2-8}
\cmidrule(lr){9-9}

& Gunma\_1 & Gunma\_2
& Toyama\_1 & Toyama\_2
& Kyoto\_1 & Kyoto\_2
& Kochi & Mie \\
\midrule
Healthy
& 448 & 236 & 82 & 1,570 & 32 & 32 & 251 & 631 \\
Verticillium Wilt
& 440 & 502 & 0 & 0 & 0 & 0 & 0 & 259 \\
Bacterial Wilt
& 554 & 222 & 0 & 1,065 & 0 & 0 & 0 & 926 \\
\bottomrule
\end{tabular}
\end{table*}

\myheading{Implementation}
Since \(\boldsymbol{\mu}_k^{0}\) is not directly observable, HeRDA approximates it by the centroid of healthy feature representations available in domain \(k\):
\begin{equation}
\tilde{\boldsymbol{\mu}}_k^{0} =
\frac{1}{N_k^{0}}
\sum_{i=1}^{N_k^{0}}
h(\boldsymbol{x}_{k,i}^{0}),
\end{equation}
where \(N_k^{0}\) denotes the number of healthy images available in domain \(k\), and \(\boldsymbol{x}_{k,i}^{0}\) denotes its \(i\)-th healthy image.
We refer to \(\tilde{\boldsymbol{\mu}}_k^{0}\) as the Healthy Reference Vector (HRV).
Each input feature is centered by the HRV as
\begin{equation}
\tilde{h}(\boldsymbol{x}) = h(\boldsymbol{x}) - \tilde{\boldsymbol{\mu}}_k^{0},
\end{equation}
and classified as
\begin{equation}
\hat{\boldsymbol{y}} = C(\tilde{h}(\boldsymbol{x})),
\end{equation}
where \(\hat{\boldsymbol{y}}\) is the predicted class label and \(C\) is the classifier.

During training, each source image's features are represented relative to the HRV of its domain. At inference, the HRV is estimated from available healthy target-domain images, without updating the model parameters.

\section{Experiments}
\label{sec:experiments}

We evaluated the effectiveness of HeRDA on a three-class eggplant disease classification task with the following classes: healthy, Verticillium wilt, and bacterial wilt. The two diseases can exhibit visually similar wilting symptoms~\cite{chen2024advances}.
Representative images of each class used in this study are shown in Fig. \ref{fig:dataset}.
Because these diseases can cause symptoms such as wilting and growth abnormalities that appear across multiple parts of the plant, we used whole-plant images rather than restricting the analysis to individual leaves.

\myheading{Dataset}
Fig. \ref{fig:dataset} and Table \ref{tab:dataset} summarize the dataset of 7,250 images from eight domains, each corresponding to a different field where the images were collected.
Differences in imaging and cultivation conditions introduce features unrelated to disease symptoms, making cross-field generalization challenging.
Some domains also lack samples from certain classes, reflecting the difficulty of collecting balanced plant disease data in real-world environments.
In the main experiments, Mie was used as the target domain and the remaining seven domains as source domains.

\myheading{Experimental Setup}
During training, each mini-batch contained at least four healthy images from each source domain, with the remaining images randomly sampled from the training data.
Source-domain HRVs were computed from these healthy images, with gradients propagated through the computation.
At inference, the HRV was estimated from \(n\) healthy target-domain images.
For comparison, we also evaluated an HRV obtained by averaging the features of all healthy source-domain images.

We used Mie as the target domain unless otherwise stated.
We first evaluated a baseline without target-domain adaptation, followed by HeRDA using \(n \in \{1,2,3,4,5,10,30,100,300,600\}\) healthy target-domain images for HRV estimation.
The \(n\) images used for HRV estimation were retained in the test set, reflecting practical scenarios where healthy references may also require diagnosis. The same applied to all comparison methods, including those using these images for fine-tuning.
To assess the effect of their inclusion, we also evaluated HeRDA with these images excluded.
We also compared class-wise confusion matrices to examine whether the performance gains extended beyond healthy-class recognition.

ViT-B/16~\cite{dosovitskiy2021an} served as the default image encoder, while ResNet50~\cite{he2016deep} and CoAtNet-2~\cite{dai2021coatnet} were evaluated as alternatives for the same classification task.
All encoders were initialized with ImageNet-pretrained weights.
Images were resized to \(224 \times 224\) and normalized without augmentation. 
Features were extracted from the pooled backbone output before a linear three-class classifier. 
Unless otherwise specified, all model parameters were optimized for 15 epochs using Adam (learning rate: \(10^{-4}\), batch size: 64).
Source data were split into training and validation sets at a 9:1 ratio, and the final-epoch checkpoint was used for evaluation.
All experiments were repeated with five random seeds, and the mean macro F1-score was reported.

To evaluate the effectiveness of HeRDA, we compared it with full fine-tuning and existing adaptation methods: DANN~\cite{ganin2016domain}, DeepCORAL~\cite{sun2016deep}, and TENT~\cite{wang2021tent}.
DANN learns domain-invariant features through adversarial training, while DeepCORAL aligns feature distributions by minimizing covariance discrepancies.
In our implementation, TENT minimizes prediction entropy on unlabeled target samples by updating only the affine parameters of BatchNorm and LayerNorm layers.
Fine-tuning + TENT applies TENT after supervised fine-tuning on labeled healthy target images.

We evaluated these methods under three settings.
In the source-only setting, the baseline, DANN, and DeepCORAL used only labeled source data, with DANN and DeepCORAL aligning features across the seven source domains.
With unlabeled target-domain data, DANN and DeepCORAL aligned source and target feature distributions, while TENT adapted the source-trained model using unlabeled target samples.
With \(n\) labeled healthy target images, full fine-tuning updated all parameters for one epoch, DANN and DeepCORAL used these images for both feature alignment and supervised classification, and Fine-tuning + TENT used them for fine-tuning before test-time adaptation.
Since DANN, DeepCORAL and TENT are not designed for settings where only \(n\) labeled healthy target-domain images are available, these results are reported only for reference.

To assess HeRDA's robustness, we also used Gunma\_1 and Gunma\_2 as target domains, both containing all three classes. HeRDA was compared with the baseline at \(n=30\) and \(n=100\) under the corresponding source-target splits.
    
\section{Results}
\label{sec:results}

\begin{figure}[t!]
\centerline{\includegraphics[width=\columnwidth] {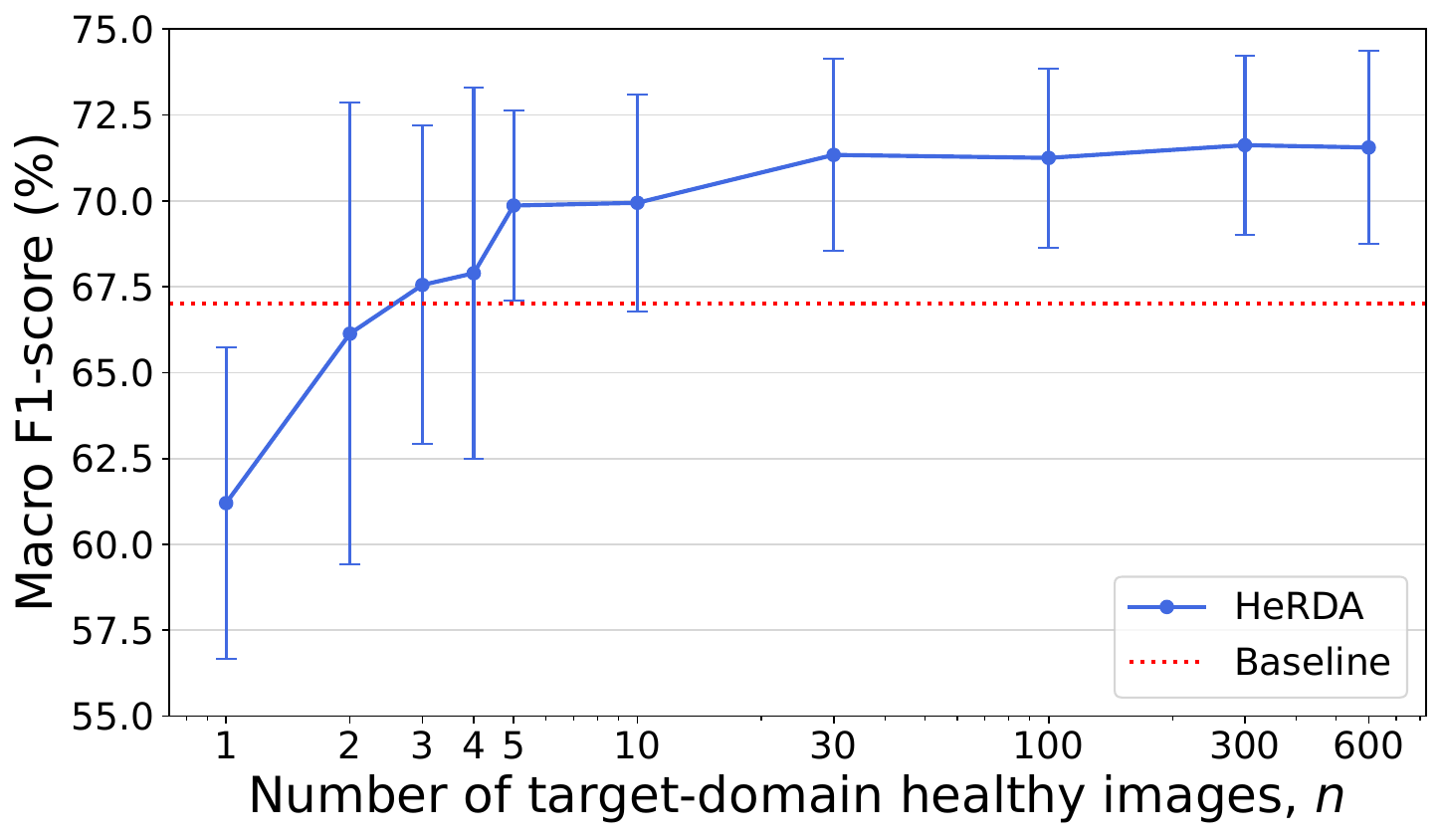}}
\caption{HeRDA performance versus the number of healthy target-domain images $n$ used for HRV estimation. Error bars show $\pm$1 standard deviation. Performance becomes relatively stable at \(n \geq 30\), with limited further improvement as \(n\) increases. The horizontal axis is shown on a logarithmic scale.}
\label{fig:plot}
\end{figure}

\myheading{Effect of Healthy References}
Fig. \ref{fig:plot} shows the classification results of HeRDA as a function of the number of healthy target-domain images \(n\) used to estimate the HRV.
The red dotted line indicates the baseline result without using healthy target-domain images.
With only a few healthy target-domain images, the macro F1-score showed substantial variability. Performance variability decreased as \(n\) increased, with relatively consistent results for \(n \geq 30\), beyond which further improvement was limited.

\begin{table}[!t]
\centering
\caption{Confusion matrices of the baseline and HeRDA.
Each row represents the ground-truth class, and each column represents
the predicted class. Values are percentages.}
\label{tab:confusion_comparison}

% (a) Baseline
\begin{minipage}{\columnwidth}
\centering
\textbf{(a) Baseline} (macro F1-score = 66.95)
\vspace{2pt}

\begin{tabular}{lrrr}
\toprule
 & Healthy & Verticillium Wilt & Bacterial Wilt \\
\midrule
Healthy           & \textbf{89.00} & 1.33  & 9.67  \\
Verticillium Wilt & 43.17 & \textbf{29.11} & 27.72 \\
Bacterial Wilt    & 12.18 & 6.13  & \textbf{81.68} \\
\bottomrule
\end{tabular}
\end{minipage}

\vspace{6pt}

% (b) HeRDA(n=30)
\begin{minipage}{\columnwidth}
\centering
\textbf{(b) HeRDA} ($n=30$; macro F1-score = 71.34)
\vspace{2pt}

\begin{tabular}{lrrr}
\toprule
 & Healthy & Verticillium Wilt & Bacterial Wilt \\
\midrule
Healthy           & \textbf{80.48} & 5.36  & 14.17 \\
Verticillium Wilt & 23.40 & \textbf{39.85} & 36.76 \\
Bacterial Wilt    & 6.52  & 3.76  & \textbf{89.72} \\
\bottomrule
\end{tabular}
\end{minipage}

\vspace{6pt}

% (c) HeRDA(n=100)
\begin{minipage}{\columnwidth}
\centering
\textbf{(c) HeRDA} ($n=100$; macro F1-score = 71.25)
\vspace{2pt}

\begin{tabular}{lrrr}
\toprule
 & Healthy & Verticillium Wilt & Bacterial Wilt \\
\midrule
Healthy           & \textbf{79.78} & 6.37  & 13.85 \\
Verticillium Wilt & 23.32 & \textbf{40.77} & 35.91 \\
Bacterial Wilt    & 6.63  & 3.82  & \textbf{89.55} \\
\bottomrule
\end{tabular}
\end{minipage}

\end{table}
Table \ref{tab:confusion_comparison} shows the confusion matrices for the baseline and HeRDA at \(n = 30\) and \(n = 100\).
The baseline frequently misclassified Verticillium wilt as healthy or bacterial wilt, whereas HeRDA improved recall for both disease classes at the cost of lower healthy-class recall, with similar class-wise trends at $n=30$ and $n=100$.

To examine the effect of including healthy images used for HRV estimation in the test set, we evaluated HeRDA without these images. 
The macro F1-scores were 71.40\% and 71.10\% for \(n=30\) and \(n=100\), respectively, versus 71.34\% and 71.25\% with them included.

\begin{table}[t]
\centering
\caption{Macro F1-scores for different target domains.}
\label{tab:target_domain_comparison}
\begin{tabular}{lrrr}
\toprule
\multirow{2.5}{*}{Target Domain}
& Baseline
& \multicolumn{2}{c}{HeRDA} \\
\cmidrule(lr){3-4}
& ($n=0$) & $n=30$ & $n=100$ \\
\midrule
Mie      & 66.95 & \textbf{71.34} & 71.25 \\
Gunma\_1 & 64.35 & 67.55 & \textbf{69.05} \\
Gunma\_2 & 74.02 & 82.86 & \textbf{82.93} \\
\bottomrule
\end{tabular}
\end{table}
\begin{table}[!t]
\centering
\caption{Macro F1-scores of HeRDA with different image encoders.
}
\label{tab:encoder}
\begin{tabular}{lrrrr}
\toprule
\multicolumn{2}{c}{} \(n\) & ViT & ResNet50 & CoAtNet \\
\midrule
Baseline &  & 66.95 & \textbf{55.36} & 69.53 \\

% \midrule
\multirow{2}{*}{HeRDA (ours)}
& 10 & 69.94 & 46.83 & 70.92 \\
& 100 & \textbf{71.25} & 47.66 & \textbf{72.97} \\
\bottomrule
\end{tabular}
\end{table}
\begin{table*}[!t]
\centering
\caption{
Comparison of macro F1-scores under different target-domain information settings.
}
\label{tab:method_comparison}

\begin{tabular}{lrrrrrr}
\toprule
\multirow{2.5}{*}{Method}
& \multicolumn{2}{c}{w/o Labeled Target Data}
& \multicolumn{4}{c}{w/ Labeled Target Healthy Images} \\
\cmidrule(lr){2-3}
\cmidrule(lr){4-7}

& Source Only
& + Unlabeled Target$^{*}$
& $n=10$
& $n=30$
& $n=100$
& $n=300$ \\
\midrule

Baseline / Fine-tuning$^\dagger$
& \textbf{66.95} & -
& 67.23 & 67.22 & 67.09 & 64.56 \\

DANN~\cite{ganin2016domain}
& 52.05 & 44.90
& 59.98 & 56.91 & 52.35 & 50.72 \\

DeepCORAL~\cite{sun2016deep}
& 65.45 & 57.23
& 59.39 & 57.40 & 52.92 & 48.31 \\

TENT~\cite{wang2021tent} / Fine-tuning + TENT$^\ddagger$
& - & 64.77
& 64.51 & 64.20 & 63.81 & 59.54 \\

\midrule

HeRDA (ours)
& 60.18 & -
& \textbf{69.94} & \textbf{71.34} & \textbf{71.25} & \textbf{71.62} \\

\bottomrule

\noalign{\vskip 3pt}

\multicolumn{7}{l}{
\footnotesize
$^{*}$ All 1,816 target samples are used as unlabeled data (631 healthy samples; 34.7\%).
}\\
\multicolumn{7}{l}{
\footnotesize
$^\dagger$ Baseline is used in the source-only setting; fine-tuning is used with target healthy images.
}\\
\multicolumn{7}{l}{
\footnotesize
$^\ddagger$ Both methods use unlabeled target data; Fine-tuning + TENT additionally uses labeled healthy images.
}

\end{tabular}
\end{table*}
Table \ref{tab:target_domain_comparison} shows the results when Mie, Gunma\_1, and Gunma\_2 were used as target domains. HeRDA improved the macro F1-score over the corresponding baseline in all three target domains.

\myheading{Encoder Comparison} 
Table \ref{tab:encoder} compares the macro F1-scores of ViT, ResNet50, and CoAtNet as image encoders for different numbers of healthy target-domain images \(n\).
For ViT and CoAtNet, HeRDA improved the macro F1-score even with \(n=10\), and gains of more than 3 percentage points were observed at \(n=100\).
In contrast, HeRDA reduced ResNet50's macro F1-score by approximately 8 percentage points relative to the baseline at both \(n=10\) and \(n=100\).

\myheading{Method Comparison}
Table \ref{tab:method_comparison} summarizes results under three adaptation settings: source-only, source with all unlabeled target data, and source with \(n\) healthy target images.
In the source-only setting, the baseline achieved the highest macro F1-score, outperforming DANN, DeepCORAL, and HeRDA.
Without labeled target data, DANN and DeepCORAL performed well below the baseline, while TENT remained relatively close.
With healthy target images, HeRDA surpassed the baseline and generally improved as \(n\) increased.
HeRDA also outperformed the compared unsupervised adaptation methods despite using only 10--300 labeled healthy target images rather than all unlabeled target samples.

\section{Discussion}
\label{sec:discussion}

\myheading{Effectiveness of Healthy References}
HeRDA improved performance using healthy target-domain images, with performance becoming relatively stable when approximately 30 or more healthy images were available.
Excluding the healthy images used for HRV estimation had little effect on the macro F1-scores, suggesting that HeRDA's performance gains were not driven by the inclusion of these images in the test set.
At both \(n=30\) and \(n=100\), recall for Verticillium wilt and bacterial wilt improved over the baseline, indicating that gains were not simply due to better healthy-class recognition. 
However, healthy-class recall decreased, potentially increasing false disease alerts and the need for follow-up inspections.
Improvements with Gunma\_1 and Gunma\_2 as target domains further suggest that HeRDA is not limited to Mie.
In contrast, source-domain HRVs degraded performance below the baseline, possibly due to source-specific characteristics irrelevant to the target domain.
This highlights the importance of estimating HRVs from healthy target-domain images.

\myheading{Dependence on Feature Representation}
HeRDA improved the macro F1-score with ViT and CoAtNet but degraded performance with ResNet50, suggesting that its effectiveness depends on the learned feature representations.
In ResNet50, domain-dependent and disease-related components may not be sufficiently separable to satisfy HeRDA's additive decomposition assumption, potentially causing HRV subtraction to suppress disease-relevant features.
Further analysis of feature-space geometry is needed to verify this hypothesis.

\myheading{Comparison with Conventional DA}
Under the source-only setting, the baseline achieved the highest macro F1-score. 
In this setting, class imbalance across domains may cause domain information to become correlated with class labels. 
Moreover, because disease characteristics can vary across cultivation conditions, enforcing domain-invariant representations may suppress useful features and therefore not always improve classification. 
These results indicate that, when the domain gap is large, reducing domain-specific information does not necessarily lead to improved classification performance.

When unlabeled target-domain data were used, DANN and DeepCORAL showed substantially lower macro F1-scores than in the source-only setting, possibly because distribution alignment can mix classes.
TENT showed only a small drop from the baseline, possibly due to its limited parameter updates.
These results highlight the difficulty of adaptation without target labels.

When \(n\) healthy target-domain images were available, HeRDA achieved the highest macro F1-score among the compared methods. 
HeRDA uses these images to estimate a domain-specific reference without additional parameter updates, allowing it to benefit from more healthy images without further training. 
In contrast, the compared methods that use labeled healthy target-domain images rely on parameter updates or feature alignment, which may introduce a bias toward the healthy class or unfavorable distribution alignment as \(n\) increases.
Although these methods were not designed for settings where only healthy target-domain samples are labeled, their performance remained below that of HeRDA even under the unlabeled-target setting, for which they are more naturally suited.

\myheading{Limitations}
HeRDA requires a sufficient number of healthy target-domain images to obtain stable performance.
Its effectiveness depends on the learned feature representation and may be limited when disease-related deviations differ substantially across domains.
Moreover, HRV estimation assumes healthy references; its robustness to diseased-image inclusion remains untested.

\section{Conclusion}
\label{sec:conclusion}

This study investigated the use of healthy target-domain images as domain-specific references for plant disease diagnosis.
HeRDA improved the macro F1-score from 66.95\% to 71.34\% using 30 healthy images, with improvements also observed across two additional target domains.
However, these gains were accompanied by reduced healthy-class recall, potentially increasing false disease alerts.
Its effectiveness also varied across image encoders, suggesting dependence on learned feature representations.
Overall, these results suggest that using healthy target-domain images as references can be more effective than using them for additional training.
By enabling adaptation without model parameter updates, HeRDA also offers potential for mobile-based plant disease diagnosis, although the trade-off between disease sensitivity and false alerts remains an important consideration.

\section*{Acknowledgment}
    This work was supported by JSPS KAKENHI Grant Number JP24K15706.

\nocite{*}
\bibliographystyle{IEEEtran}
\bibliography{ref}

@misc{fao_plant_production_about,
    title={{About FAO's work on plant Production and Protection}},
    author={{Food and Agriculture Organization of the United Nations}},
    howpublished={\url{https://www.fao.org/plant-production-protection/about/}},
    year={2026},
    note={Accessed: 2026-09-10}
}

@article{mohanty2016using,
    title={{Using Deep Learning for Image-Based Plant Disease Detection}},
    author={Mohanty, Sharada P and Hughes, David P and Salath{\'e}, Marcel},
    journal={Frontiers in Plant Science},
    volume={7},
    number={},
    pages={1419},
    year={2016}
}

@inproceedings{shibuya2021validation,
    title={{Validation of Prerequisites for Correct Performance Evaluation of Image-based Plant Disease Diagnosis using Reliable 221K Images Collected from Actual Fields}},
    author={Shibuya, Shogo and Cap, Quan Huu and Nagasawa, Shunta and Kagiwada, Satoshi and Uga, Hiroyuki and Iyatomi, Hitoshi},
    booktitle={Proc. of AAAI Workshop on AI for Agriculture and Food Systems (AIAFS)},
    year={2022}
}

@inproceedings{kanno2021ppig,
    title={{PPIG: Productive and Pathogenic Image Generation for Plant Disease Diagnosis}},
    author={Kanno, Satoi and Nagasawa, Shunta and Cap, Quan Huu and Shibuya, Shogo and Uga, Hiroyuki and Kagiwada, Satoshi and Iyatomi, Hitoshi},
    booktitle={Proc. of IEEE-EMBS Conference on Biomedical Engineering and Sciences (IECBES)},
    year={2021}
}

@article{muhammad2023harnessing,
    title={{Harnessing the power of diffusion models for plant disease image augmentation}},
    author={Muhammad, Abdullah and Salman, Zafar and Lee, Kiseong and Han, Dongil},
    journal={Frontiers in Plant Science},
    volume={14},
    number={},
    pages={1280496},
    year={2023}
}

@inproceedings{muandet2013domain,
    title={{Domain Generalization via Invariant Feature Representation}},
    author={Muandet, Krikamol and Balduzzi, David and Sch{\"o}lkopf, Bernhard},
    booktitle={Proc. of ICML},
    year={2013}
}

@inproceedings{bendavid2006analysis,
    title={{Analysis of Representations for Domain Adaptation}},
    author={Ben-David, Shai and Blitzer, John and Crammer, Koby and Pereira, Fernando},
    booktitle={{Proc. of NIPS}},
    year={2006}
}

@article{wu2023from,
    title={{From Laboratory to Field: Unsupervised Domain Adaptation for Plant Disease Recognition in the Wild}},
    author={Xinlu Wu  and Xijian Fan  and Peng Luo  and Sruti Das Choudhury  and Tardi Tjahjadi  and Chunhua Hu },
    journal={Plant Phenomics},
    volume={5},
    number={},
    pages={0038},
    year={2023}
}

@inproceedings{wang2021tent,
    title={{Tent: Fully Test-Time Adaptation by Entropy Minimization}},
    author={Dequan Wang and Evan Shelhamer and Shaoteng Liu and Bruno Olshausen and Trevor Darrell},
    booktitle={Proc. of ICLR},
    year={2021}
}

@inproceedings{kudo2024few,
    title={{Few-shot Metric Domain Adaptation: Practical Learning Strategies for an Automated Plant Disease Diagnosis}},
    author={Kudo, Shoma and Kagiwada, Satoshi and Iyatomi, Hitoshi},
    booktitle={Proc. of AAAI Workshop on AI to Accelerate Science and Engineering (AI2ASE)},
    year={2025}
}

@inproceedings{nogami2025robust,
    title={{Robust Plant Disease Diagnosis with Few Target-Domain Samples}}, 
    author={Nogami, Takafumi and Kagiwada, Satoshi and Iyatomi, Hitoshi},
    booktitle={Proc. of VCIP}, 
    year={2025}
}

@article{yang2024from,
    title={{From laboratory to field: cross-domain few-shot learning for crop disease identification in the field}}, 
    author={Yang, Sen  and Feng, Quan  and Zhang, Jianhua  and Yang, Wanxia  and Zhou, Wenwei  and Yan, Wenbo },              
    journal={Frontiers in Plant Science},    
    volume={15},
    number={},
    pages={1434222},
    YEAR={2024},
}

@inproceedings{motiian2017few,
    title={{Few-Shot Adversarial Domain Adaptation}},
    author={Motiian, Saeid and Jones, Quinn and Iranmanesh, Seyed Mehdi and Doretto, Gianfranco},
    booktitle={Proc. of NIPS},
    year={2017}
}

@inproceedings{zheng2023toward,
    title={{Toward Understanding Generative Data Augmentation}},
    author={Chenyu Zheng and Guoqiang Wu and Chongxuan Li},
    booktitle={Proc. of NeurIPS},
    year={2023}
}

@inproceedings{wang2023lost,
    title={{Lost Domain Generalization Is a Natural Consequence of Lack of Training Domains}},
    author={Wang, Yimu and Wu, Yihan and Zhang, Hongyang},
    booktitle={Proc. of AAAI},
    year={2024}
}

@article{guarneros2021a,
    title={{A study of the effects of negative transfer on deep unsupervised domain adaptation methods}},
    author={Jim{\'e}nez-Guarneros, Magdiel and G{\'o}mez-Gil, Pilar},
    journal={Expert Systems with Applications},
    volume={167},
    number={},
    pages={114088},
    year={2021}
}

@inproceedings{saito2019semi,
    title={{Semi-Supervised Domain Adaptation via Minimax Entropy}}, 
    author={Saito, Kuniaki and Kim, Donghyun and Sclaroff, Stan and Darrell, Trevor and Saenko, Kate},
    booktitle={Proc. of ICCV}, 
    year={2019}
}

@article{xu2024plant,
    title={{Plant disease recognition datasets in the age of deep learning: challenges and opportunities}},
    author={Xu, Mingle  and Park, Ji-Eun  and Lee, Jaehwan  and Yang, Jucheng  and Yoon, Sook },
    journal={Frontiers in Plant Science},
    volume={15},
    number={},
    pages={1452551},
    year={2024},
}

@article{chen2024advances,
    title={{Advances in the detection technology of vegetable soil borne fungi and bacteria}},  
    author={Chen, Lida  and Lü, Guiyun  and Yang, Songhan  and Gong, Binbin  and Lu, Yusong  and Wu, Xiaolei  and Li, Jingrui  and Gao, Hongbo },  
    journal={Frontiers in Microbiology},     
    volume={15},
    number={},
    pages={1460729},
    year={2024},
}

@inproceedings{dosovitskiy2021an,
    title={{An Image is Worth 16x16 Words: Transformers for Image Recognition at Scale}},
    author={Alexey Dosovitskiy and Lucas Beyer and Alexander Kolesnikov and Dirk Weissenborn and Xiaohua Zhai and Thomas Unterthiner and Mostafa Dehghani and Matthias Minderer and Georg Heigold and Sylvain Gelly and Jakob Uszkoreit and Neil Houlsby},
    booktitle={Proc. of ICLR},
    year={2021}
}

@inproceedings{he2016deep,
    title={{Deep Residual Learning for Image Recognition}}, 
    author={He, Kaiming and Zhang, Xiangyu and Ren, Shaoqing and Sun, Jian},
    booktitle={Proc. of CVPR}, 
    year={2016}
}

@inproceedings{dai2021coatnet,
    title={{CoAtNet: Marrying Convolution and Attention for All Data Sizes}},
    author={Dai, Zihang and Liu, Hanxiao and Le, Quoc V. and Tan, Mingxing},
    booktitle={Proc. of NeurIPS},
    year={2021},
}

@article{ganin2016domain,
    title   = {Domain-Adversarial Training of Neural Networks},
    author  = {Yaroslav Ganin and Evgeniya Ustinova and Hana Ajakan and Pascal Germain and Hugo Larochelle and Fran{\c{c}}ois Laviolette and Mario Marchand and Victor Lempitsky},
    journal = {Journal of Machine Learning Research},
    volume  = {17},
    number  = {59},
    pages   = {1--35},
    year    = {2016},
}

@inproceedings{sun2016deep,
    title={{Deep CORAL: Correlation Alignment for Deep Domain Adaptation}},
    author={Sun, Baochen and Saenko, Kate},
    booktitle={Proc. of ECCV Workshops},
    year={2016}
}

@inproceedings{khehra2026uav,
    title={{UAV-assisted MinMax Entropy and Artificial Intelligence-based Semi Supervised Domain Adaptation Approach for Rice Disease Detection}}, 
    author={Khehra, Harnoor Kaur and Khehra, Baljit Singh and Singh, Arjan},
    booktitle={Proc. of ICoECIT}, 
    year={2026}
}

@article{upadhyay2025deep,
    title={{Deep learning and computer vision in plant disease detection: a comprehensive review of techniques, models, and trends in precision agriculture}},
    author={Upadhyay, Abhishek and Chandel, Narendra Singh and Singh, Krishna Pratap and Chakraborty, Subir Kumar and Nandede, Balaji M and Kumar, Mohit and Subeesh, A and Upendar, Konga and Salem, Ali and Elbeltagi, Ahmed},
    journal={Artificial Intelligence Review},
    volume={58},
    number={3},
    pages={92},
    year={2025}
}

@article{zhan2025domain,
    title={{Domain generalization plant leaf disease recognition: Toward from laboratory to field}},
    author = {Kun Zhan and Yingqiong Peng and Muxin Liao and Yinglong Wang},
    journal={Engineering Applications of Artificial Intelligence},
    volume={156},
    number={},
    pages={111168},
    year = {2025}
}

@article{prasad2024cross,
    title = {{Cross-Domain Adaptation Techniques for Robust Plant Disease Detection: A DANN-CORAL Hybrid Approach}},
    author = {Prasad, Pulicherla Siva and Agniraj, Senthilrajan},
    journal = {International Journal of Experimental Research and Review},
    volume = {42},
    number={},
    pages = {68--84},
    year = {2024},
}

@article{fu2025robust,
    title = {{Robust crop disease detection using multi-domain data augmentation and isolated test-time adaptation}},
    author = {Fu, Rui and Han, Jiao and Sun, Yumei and Wang, Shiyu and Al-Absi, Mohammed Abdulhakim and Wang, Xuewei and Sun, Hao},
    journal = {Expert Systems with Applications},
    volume = {281},
    number = {1},
    pages = {127324},
    year = {2025},
}

\end{document}